\documentclass[letterpaper]{article}
\usepackage[ccby]{aaai2027}
\usepackage{amsmath,amssymb,amsthm}
\usepackage[hyphens]{url}  
\usepackage{graphicx} 
\usepackage{natbib}  
\usepackage{caption} 
\usepackage{algorithm}
\usepackage{algorithmicx}
\usepackage{algpseudocode}%

\usepackage{newfloat}
\usepackage{listings}
\DeclareCaptionStyle{ruled}{labelfont=normalfont,labelsep=colon,strut=off} 
\floatstyle{ruled}
\newfloat{listing}{tb}{lst}{}
\floatname{listing}{Listing}

\usepackage{booktabs}

\usepackage{subcaption}
\usepackage{multirow}
\usepackage{tabularx}

\newcolumntype{C}{>{\centering\arraybackslash}X}

\usepackage{xcolor}

\newcommand{\PAP}{\textsc{PAP}}
\newcommand{\ProxyAcc}{\textsc{ProxyAcc}}

\theoremstyle{plain}
\newtheorem{proposition}{Proposition}

\theoremstyle{plain}
\newtheorem{lemma}{Lemma}

\theoremstyle{definition}
\newtheorem{definition}{Definition}
\newtheorem{theorem}{Theorem}

\algnewcommand{\Input}[1]{%
  \State \textbf{Input:}
  \hspace*{\algorithmicindent}\parbox[t]{.8\linewidth}{\raggedright #1}
}
\algnewcommand{\Parameters}[1]{%
  \State \textbf{Parameters:}
  \hspace*{\algorithmicindent}\parbox[t]{.8\linewidth}{\raggedright #1}
}
\algnewcommand{\Output}[1]{%
  \State \textbf{Output:}
  \hspace*{\algorithmicindent}\parbox[t]{.8\linewidth}{\raggedright #1}
}
\algnewcommand{\Returns}[1]{%
  \State \textbf{Return:}
  \hspace*{\algorithmicindent}\parbox[t]{.8\linewidth}{\raggedright #1}
}

\title{Reliable Model Selection for Positive-Unlabeled Learning, Under Label Bias and Class Imbalance}
\author {
    Elias Zavitsanos\textsuperscript{\rm 1},
    Konstantinos Bougiatiotis\textsuperscript{\rm 1},
    Andreas Sideras\textsuperscript{\rm 1, \rm 2},
    Georgios Paliouras\textsuperscript{\rm 1}
}
\affiliations {
    \textsuperscript{\rm 1}Institute of Informatics and Telecommunications, NCSR Demokritos, Greece\\
    \textsuperscript{\rm 2}Department of Digital Systems, University of Piraeus, Greece\\
    izavits@iit.demokritos.gr, bogas.ko@iit.demokritos.gr, andreasideras@iit.demokritos.gr, paliourg@iit.demokritos.gr
}

\begin{document}

\maketitle

\begin{abstract}
Model selection in Positive-Unlabeled (PU) learning requires evaluating classifiers on a validation set where only a subset of positive examples are labeled and all negatives are unobserved. This area of research is highly unaddressed, especially in challenging settings with label bias and severe class imbalance. Standard measures are unreliable in such settings because they make the following unrealistic assumptions: (a) treat unlabeled examples as negatives, (b) assume that positives are labeled uniformly at random, or (c) ignore the class imbalance in the data. In this work, we introduce \emph{Proxy Average Precision} (\PAP{}), an inverse-probability-weighted (IPW) adaptation of Average Precision that corrects for label bias under realistic Selected At Random (SAR) assumptions. We first demonstrate on a synthetic dataset that standard Average Precision and other measures suggested in the literature do not distinguish a well-calibrated model from a biased one under SAR, while $\PAP$ does. Further, real-world experiments across twelve benchmark datasets, different hidden-positive ratios, and using ten different classifiers, confirm that $\PAP$ more reliably identifies the best-performing classifier than competing measures.
\end{abstract}


\section{Introduction}\label{sec:introduction}
Positive-Unlabeled (PU) learning addresses binary classification problems in which the training set contains a set of labeled positive examples and a larger set of unlabeled examples, comprising a mixture of hidden positives and true negatives. This setting arises frequently in practice. For example, in a medical registry, labels confirm disease cases but cannot always certify the absence of disease. Also, in web crawling, a collection of documents is explicitly tagged as relevant but there is no verified irrelevant set. In fraud detection, a system flags known incidents but cannot confirm all benign cases. In all the above cases, the goal remains the same: learn a binary classifier that distinguishes positive from negative examples, given that during training the learner has access only to positive and unlabeled instances.

Substantial work has resulted in a variety of learning algorithms from positive and unlabeled data \cite{elkan2008,mordelet2014, Plessis2015, kiryo2017}. However, comparatively little attention has been paid to a prerequisite problem that precedes any deployment decision, that is \emph{model selection}. Given several candidate classifiers trained on PU data, selecting the best one is non-trivial when the validation set is itself PU and ground-truth labels are not available for the unlabeled data. Most prior work sidesteps this by assuming a fully labeled validation set or treating unlabeled instances as negative. Recent work has revealed this gap and identifies PU-only model selection criteria as a central open problem for realistic evaluation \cite{wang2026pubench}.

Given PU data with severe class imbalance, a naive approach to model selection would use the Average Precision measure, treating unlabeled examples as negatives. This introduces a systematic bias, since hidden positives in the unlabeled set are penalized as false positives, and therefore, scores reflect the fraction and distribution of hidden positives rather than true classifier performance. The existing alternative, Proxy Accuracy \cite{wang2026pubench}, corrects for labeling bias under SCAR, where labeled positives are representative of all positives, but (i) relies on a hard prediction threshold rather than the full ranking, and (ii) ignores the labeling mechanism of positives, leaving it blind to SAR scenarios in which certain positive subpopulations are systematically less likely to be labeled.

To address PU model selection under SAR and class imbalance, we propose Proxy Average Precision (\PAP), a ranking measure, suitable for the harder SAR setting. \PAP{} constructs a proxy precision-recall curve using Inverse-Propensity Weighting (IPW) over the labeled positive set, up-weighting examples in low-propensity regions where labeling is sparse. The area under this curve yields a robust estimate of ranking quality for model selection. 

In summary, we contribute the following: (1) We introduce \PAP{}, a new evaluation measure for PU model selection that leverages PU validation data under SAR and class imbalance. (2) We show that \PAP{} recovers the true Average Precision exactly under SCAR, and that inverse-propensity weighting of recall extends this to SAR, yielding an unbiased model-selection criterion when the propensity score is known. (3) We characterize, on synthetic data, the failure modes of existing measures. Specifically, standard AP fails to choose the best model under SAR, and Proxy Accuracy produces inflated scores that fail to select good models. In contrast, \PAP{} remains robust under both SAR and heavily-imbalanced scenarios. (4) We conduct real-world experiments on twelve datasets with ten classifiers at three hidden-positive ratios, showing that \PAP{} achieves a statistically significant improvement in model selection, over both standard AP and Proxy Accuracy under SAR. (5) Finally, we show how to perform PU model selection when propensities are unknown.


The rest of the paper is structured as follows. The next section provides the problem formulation and existing approaches. Subsequent sections present \PAP{}, motivate the approach using synthetic data, and evaluate it on real data alongside practical considerations. The final section concludes the paper.

\section{Background and Problem Setting}\label{sec:background}

\subsection{Problem Formulation}\label{sec:problem_formulation}
Let $\mathcal{X} \subseteq \mathbb{R}^d$ be the feature space and $Y \in \{0,1\}$ the binary class label. We denote by $\pi = P(Y=1)$ the positive class prior. In PU learning the learner observes pairs $(x_i, s_i)$, where $s_i \in \{0,1\}$ is
the PU label: $s_i = 1$ if example $i$ is a \emph{labeled positive}, and $s_i = 0$
if it is \emph{unlabeled} (either a hidden positive or a true negative).
Crucially, $s_i = 1 \Rightarrow y_i = 1$, but $s_i = 0$ does not imply $y_i = 0$.

The relationship between $Y$ and $S$ is governed by the \emph{propensity
score}:
\begin{equation}
  e(x) \;=\; P(S=1 \mid X=x,\, Y=1).
\end{equation}

\begin{figure}
    \centering
    \includegraphics[width=\linewidth]{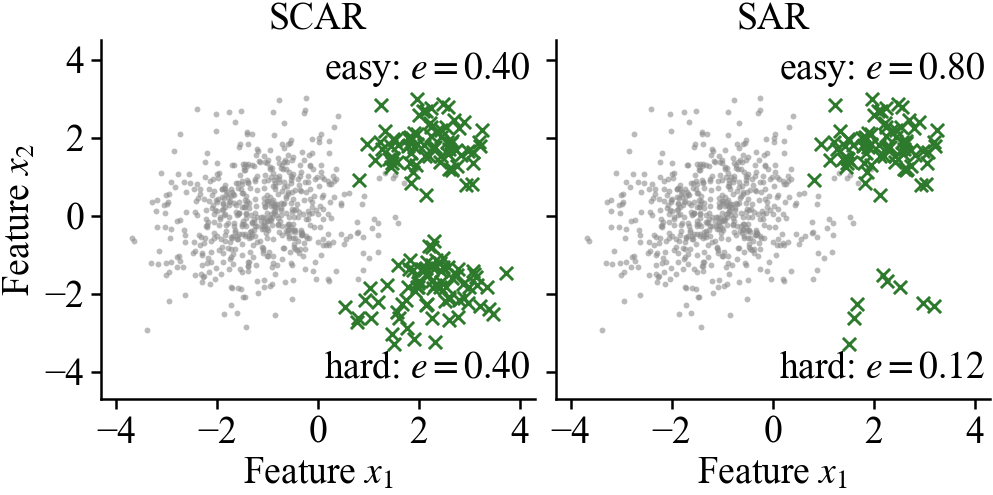}
    \caption{Labeling propensity under SCAR and SAR.}
    \label{fig:propensity}
\end{figure}

In the SCAR assumption we have $e(x) = c$ for all $x$, i.e., the labeling probability is constant across all positives. This implies $P(S=1\mid X=x) = c \cdot P(Y=1\mid X=x)$, so labeled positives are a uniformly random subset of all positives. However, in the more realistic SAR assumption $e(x)$ varies with $x$. In many real domains, positives that are ambiguous or located in sparse data regions are less likely to be labeled. This creates a non-uniform distribution of labeled positives that biases any measure which ignores it. The strength of this non-uniformity is governed by how sharply $e(x)$ varies across the feature space. Figure \ref{fig:propensity} illustrates this. Under SCAR (left), all positives share the same labeling propensity and the labeled set is representative of the positive distribution. Under SAR (right), labeled positives over-represent the easy region (upper cluster), while hard positives (lower cluster) are rarely labeled, biasing naive measures.

In this context, we address the \emph{model selection} problem under the SAR
assumption with class imbalance: given a PU validation set
$\mathcal{D}_{\mathrm{val}} = \{(x_i, s_i)\}_{i=1}^{n}$, which we partition into
the labeled positives $\mathcal{D}_P = \{x_i \in \mathcal{D}_{\mathrm{val}} : s_i = 1\}$
and the unlabeled examples $\mathcal{D}_U = \{x_i \in \mathcal{D}_{\mathrm{val}} : s_i = 0\}$,
and candidate classifiers $\{f_1, \dots, f_K\}$ producing scores in $[0,1]$,
identify the classifier whose ranking most closely agrees with the ground-truth
ranking induced by an oracle Average Precision (i.e., which would have access to
the actual ground-truth labels): $\mathrm{AP}(y, f(x))$.

\subsection{Existing Approaches}\label{sec:existing_approaches}
PU learning has progressed rapidly, with most methods falling into three families: two-step, biased learning, and class-prior-based \cite{Bekker2020}.

\emph{Two-step methods} first identify reliable negatives, and sometimes positives, in the unlabeled set, and then train a supervised classifier \cite{Fung2006}. Strategies include spy-based selection with EM \cite{Li2007, Yu2007}, iterative SVM and Rocchio schemes \cite{Peng2008, Li2010}, and clustering to select negatives far from the positives \cite{Vasighizaker2018, Mignone2020a}. Their common reliance on a sufficiently large labeled seed set \cite{Uden2007} hampers use under class imbalance. Casting the first step as anomaly detection partly addresses this \cite{Li2007}, while a recent method adapts Isolation Forest to relabel or discard unreliable negatives, reducing the problem to supervised learning \cite{Ortega2023}.

\emph{Biased learning} treats unlabeled data as negative with label noise. Biased SVMs penalize positive and negative errors asymmetrically \cite{Liu2003b}, with extensions using iterative penalties, instance-based weights, and weighted logistic regression \cite{Ke2012, Liu2005}. Bagging SVMs reduce negative-class bias by aggregating over unlabeled subsets \cite{Claesen2015a}, while other variants add same-label proximity regularization \cite{Suykens1999, Ke2018}.

\emph{Class-prior-based methods} assume a known or estimable prior \cite{Bekker2018a, Ramaswamy2016, Plessis2017}. Building on early example-duplication \cite{elkan2008}, cost-sensitive risk minimizers reweight positive and unlabeled data to approximate the classification risk \cite{Plessis2014}, enabling PU adaptations of logistic regression \cite{Plessis2015} and neural networks \cite{kiryo2017}. These are state-of-the-art but struggle under severe imbalance. There are however, exceptions that target this challenge. Imbalanced nnPU oversamples positives \cite{Su2021}, and PU Hellinger trees adapt Hellinger-distance splitting for imbalanced PU data \cite{PUHellinger}, though both rely on SCAR and become biased under SAR.

Across all these approaches, evaluation remains a challenge. Many methods rely on validation sets with both positive and negative labels for model selection \cite{Chen2020b, Zhu2023b, Long2024}, which is impractical and contradicts the premise of PU learning \cite{elkan2008}, since available negatives would favor supervised training \cite{Sakai2017}. This motivates benchmarks and model-selection criteria that use only positive and unlabeled validation data.

\section{Model Selection}\label{sec:model_selection}
\subsection{Motivation}
Unlike supervised learning, where a validation set or $k$-fold cross-validation selects the best classifier, PU learning offers no verifiable negatives at validation time, making model selection non-trivial. Prior work typically assumes a labeled validation set, contradicting the PU premise.

Recently, Proxy Accuracy \cite{wang2026pubench} has been proposed, which can be computed from PU validation data alone when the class prior $\pi$ is known or estimable. Under SCAR, the true accuracy satisfies:
\begin{equation}\label{eq:acc}
  \mathrm{Acc}
    = \pi \cdot P(f{=}1 \mid Y{=}1)
    + (1{-}\pi) \cdot P(f{=}0 \mid Y{=}0).
\end{equation}
Since labeled positives are representative of all positives under SCAR, $P(f{=}1\mid Y{=}1) \approx P(f{=}1\mid S{=}1)$. Substituting and rearranging Eq. \ref{eq:acc}:
\begin{equation}
\begin{split}
  (1-\pi)\cdot P(f{=}0 \mid Y{=}0) \\
    = P(f{=}0) - \pi\bigl(1 - P(f{=}1 \mid S{=}1)\bigr),
    \end{split}
\end{equation}
\begin{equation}
  \ProxyAcc
    = 2\pi \cdot P(f{=}1 \mid S{=}1) + P(f{=}0) - \pi. \label{eq:proxyacc}
\end{equation}
Proxy Accuracy has two limitations: it measures all errors equally, discarding ranking information that is especially valuable under severe imbalance, and it assumes SCAR, leaving it insensitive to \emph{where} labeled positives appear. Also, when negatives dominate, it can lead to inflated scores that fail to separate good from bad candidate classifiers.

On the other hand, standard Average Precision (AP), commonly-used for imbalanced data,
\begin{equation}
  \text{AP} \;=\; \mathrm{AP}(s,\, f(x)),
\end{equation}
is also biased. Good classifiers that correctly rank hidden positives highly are penalized, since those examples appear as false positives when $s=0$. 

We therefore seek a measure that approximates the true Average Precision under SAR and class imbalance, rewarding classifiers that identify positives in low-propensity regions. A classifier that recovers positives also in the hard region should score higher than one succeeding only in the easy region, as it generalizes better to hard positives hidden at test time.

\subsection{Proxy Average Precision}
In order to address the shortcomings of existing measures, we introduce \emph{Proxy Average Precision} (\PAP{}). We present the main derivation under the SAR setting as it is the most general and practically relevant case for label bias. The simpler SCAR setting is then recovered as a special case, in which all positive examples have the same selection probability. We return to this connection at the end of the section and show that, under SCAR, \PAP{} reduces to a constant rescaling of the standard observed-label Average Precision, and therefore induces the same ordering of rankings.

\subsubsection{Problem Setup and Notation.} \label{sec:pap_setup} 
Let $f:\mathcal{X}\to\mathbb{R}$ be a scoring function, with larger scores indicating stronger evidence for the positive class. For a threshold $t \in \mathbb{R}$, define 
\begin{align}
R_f(t)
&:= \mathbb{P}\bigl(f(X)\ge t \mid Y=+1\bigr),
\label{eq:pap_true_recall}
\\
Q_f(t)
&:= \mathbb{P}\bigl(f(X)\ge t\bigr).
\label{eq:pap_marginal_survival}
\end{align}
Here $R_f(t)$ is the true positive-class recall at threshold $t$, and
$Q_f(t)$ is the marginal fraction of examples scoring above $t$. The target population precision is
\begin{equation}
\mathrm{Prec}_f(t)
=
\mathbb{P}\bigl(Y=+1 \mid f(X)\ge t\bigr)
\stackrel{\eqref{eq:pap_true_recall},\eqref{eq:pap_marginal_survival}}{=}
\frac{\pi R_f(t)}{Q_f(t)}.
\label{eq:pap_precision_decomposition}
\end{equation}

This identity is essentially Bayes' rule with $\pi := P(Y=+1)$ the class prior. Importantly, it expresses the precision in terms of two quantities that can be estimated from any existing PU validation data: $Q_f(t)$ from the marginal sample distribution $\mathcal{D}_{val} = \mathcal{D}_P \cup \mathcal{D}_U$, which contains both the unlabeled $\mathcal{D}_U$ and the labeled positives $\mathcal{D}_P$, and $R_f(t)$ from  $\mathcal{D}_P$. Using these two quantities we estimate the average precision of the function $f$ in the SAR scenario as follows.

\subsubsection{SAR-based Derivation of Proxy Average Precision.} \label{sec:pap_sar_derivation} 

Average Precision can be written as the area under the precision-recall curve,
with thresholds varying from high to low scores:
\begin{equation}
\mathrm{AP}(f)
\;=\; \int_0^1 \mathrm{Prec}_f(R_f)\, dR
\;=\; \int_{-\infty}^{+\infty} \mathrm{Prec}_f(t)\, dR_f(t).
\label{eq:auprc_integral}
\end{equation}

As shown above, both $\mathrm{Prec}_f(t)$ and $R_f(t)$ can be estimated directly from the PU validation data. However, under SAR the labeled positives are not distributed as $p(x \mid Y=+1)$ but rather as the propensity-biased distribution

\begin{equation}
p(x \mid Y = +1, S = 1)
\;=\; \frac{p(x \mid Y = +1)\, e(x)}{\mathbb{E}[e(X) \mid Y=+1]},
\label{eq:labeled_pos_density_sar}
\end{equation}
where $S \in \{0,1\}$ is the label indicator and $e(x) := P(S=1 \mid Y=+1, X=x)$ is the propensity score. A naive empirical recall
$\widehat{R}^{\mathrm{naive}}_f(t) := |\{x_j \in \mathcal{D}_P : f(x_j) \geq t\}| / |\mathcal{D}_P|$
therefore estimates $P(f(X) \geq t \mid Y = +1, S = 1)$ rather than the target
$R_f(t) = P(f(X) \geq t \mid Y = +1)$, rewarding the selection mechanism rather
than the underlying positive class.



This bias on recall can be removed by Inverse-Propensity Weighting. We first introduce the following lemma:

\begin{lemma}[Inverse-propensity identity]
\label{lem:ipw}
If $e(x) > 0$, then for any integrable $g$,
\begin{equation}
\mathbb{E}_{p(x \mid Y=+1)}[g(X)]
\;=\;
\frac{\mathbb{E}_{p(x \mid Y=+1, S=1)}\!\left[\,g(X)/e(X)\,\right]}
     {\mathbb{E}_{p(x \mid Y=+1, S=1)}\!\left[\,1/e(X)\,\right]}, 
\label{eq:ipw_identity}
\end{equation}
\end{lemma}

with its proof provided in the Appendix 1. Intuitively, labeled positives are drawn from a reweighted version of the true positive distribution, where samples with larger propensity $e(x)$ are more likely to appear. Weighting by $1/e(x)$ corrects this bias, while the denominator normalizes the weights.

Setting $g(X) = \mathbb{I}[f(X) \ge t]$ in Lemma~\ref{lem:ipw}, with $\mathbb{I}$ being the identity function,  
yields the IPW form of recall,

\begin{align}
R_f^{SAR}(t)
&=
\mathbb{E}_{p(x\mid Y=+1)}
\!\left[\mathbb{I}\{f(X)\ge t\}\right]
\nonumber \\
&=
\frac{
\mathbb{E}_{p(x \mid Y=+1, S=1)}
\!\left[\mathbb{I}\{f(X) \ge t\}/e(X)\right]
}{
\mathbb{E}_{p(x \mid Y=+1, S=1)}
\!\left[1/e(X)\right]
},
\label{eq:recall_ipw_form}
\end{align}

\noindent which translates to the empirical estimator over the positive-labeled cases
\begin{equation}
\widehat{R}_{\mathrm{SAR}}(t)
:=
\frac{\sum_{i=1}^{|D_{P}|} \dfrac{1}{\hat{e}(x_i^P)}\,\mathbb{I}[f(x_i^P)\ge t]}
     {\sum_{i=1}^{|D_{P}|} \dfrac{1}{\hat{e}(x_i^P)}},
\label{eq:ipw_recall}
\end{equation}

\noindent with $\hat{e}(x)$ being an empirical estimate of the propensity, using an appropriate method, such as LBE~\cite{LBE2022}.

In contrast, the marginal survival $Q_f(t)=\mathbb{P}(f(X)\ge t)$ can be estimated directly from the marginal distribution
$\mathcal{D}_{val}=\mathcal{D}_P\cup\mathcal{D}_U$ and does not require any propensity correction. 

Thus, combining the inverse-propensity recall with  Eq.~\eqref{eq:pap_precision_decomposition} yields 
the SAR PU-calibrated precision function:
\begin{equation}
\mathrm{Prec}_{\mathrm{SAR}}(t)
:=
\frac{\pi\,R^{SAR}_f(t)}{Q_f(t)},
\label{eq:PrecHat_PU_SAR}
\end{equation}

\noindent Now, plugging in the updated form of Precision from Eq.~\eqref{eq:pap_precision_decomposition} into Eq.~\eqref{eq:auprc_integral} gives the following proposition:

\begin{proposition}[Population exactness, SAR]
\label{prop:pauprc_sar_exact}
Under the SAR labeling mechanism with $e(x) > 0$ and known $\pi$, for every scoring function $f$,
\begin{equation}
\mathrm{AP}_{\mathrm{SAR}}(f)
:= 
\int_{-\infty}^{+\infty}
   \frac{\pi\, R_f^{SAR}(t)}{Q_f(t)}\, dR_f^{SAR}(t)
= \mathrm{AP}(f).
\label{eq:equivalance}
\end{equation}
\end{proposition}

Its proof can be found in the Appendix 1. Intuitively, IPW recovers the true positive-class recall $R_f(t)$ from the propensity-biased labeled positives. Substituting this corrected recall into the Bayes precision identity reconstructs the same precision--recall curve, and therefore the same AP. The implication for model selection is that $\mathrm{AP}_{\mathrm{SAR}}$
strictly agrees with AP, so it is a valid model
selection criterion in PU validation.

\subsubsection{Empirical Estimation.}
In practice, we work with the empirical proxy precision
\begin{equation}
\widehat{\mathrm{Prec}}(t) \;:=\; \frac{\hat{\pi}\, \widehat{R}_{\mathrm{SAR}}}{\widehat{Q}(t)},
\label{eq:proxy_prec}
\end{equation}

\noindent where $\widehat{R}_{SAR}$ is the IPW estimator from Eq.~\eqref{eq:ipw_recall} , and $\widehat{Q}(t) = |\{i : f(x_i) \ge t\}|/n$ is the  survival sample average over the marginal distribution $\mathcal{D}_{val} \sim p(x)$.

\begin{definition}[\PAP]
\label{def:pap}
Let $\tau_1 > \tau_2 > \cdots > \tau_K$ be the \emph{distinct} classifier scores of labeled positives sorted in descending order, and set the empirical recall at the lowest scoring level equal to zero: $\widehat{R}(\tau_0) = 0$. The \emph{Proxy Average Precision} is the
right-endpoint Riemann sum of the empirical PR curve:
\begin{equation}
\PAP
\;=\;
\sum_{k=1}^{K}
\widehat{\mathrm{Prec}}(\tau_k)\;\bigl[\widehat{R}(\tau_k) - \widehat{R}(\tau_{k-1})\bigr] = \widehat{\mathrm{AP}_{\mathrm{SAR}}}.
\label{eq:pap}
\end{equation}
\end{definition}

Hence, \PAP{} is the standard step-function discretization of the $\mathrm{AP}_{\mathrm{SAR}}$ integral of Eq.~\eqref{eq:auprc_integral}, with the SAR-based specification, where the recall increments are computed using inverse-propensity weights, correcting for biased positive-label observation.

\subsubsection{SCAR as a Special Case.} \label{sec:pap_scar_special_case} 

Under SCAR, every positive example has the same probability of being labeled: 

\begin{equation} 
e(x) \equiv c, \qquad 0<c\le 1. 
\end{equation} 
\noindent Consequently, the labeled-positive distribution coincides with the latent positive distribution, 
\begin{equation} 
p(x\mid Y=+1,S=1)=p(x\mid Y=+1), 
\end{equation} 
and the inverse-propensity weights in Eq.~\eqref{eq:ipw_recall} are constant. They therefore cancel, yielding 
\begin{equation} 
\widehat R_{\mathrm{SCAR}}(t) = \frac{1}{|\mathcal{D}_P|} \sum_{i\in\mathcal{D}_P} \mathbb{I}\{f(x_i)\ge t\}. 
\label{eq:pap_scar_recall} 
\end{equation} 

\begin{theorem}[Finite-sample equivalence under SCAR] \label{thm:pap_scar_equivalence} Let $\widehat{\rho}=|\mathcal{D}_P|/n$ be the observed positive-label rate, and let $\widehat{\pi}>0$ be a fixed estimate of the positive-class prior. Under SCAR, for every scoring function $f$, 
\begin{equation} 
PAP_{\mathrm{SCAR}}(f) = \frac{\widehat{\pi}}{\widehat{\rho}}\, \mathrm{AP}(f), \label{eq:pap_scar_scaled_ap} 
\end{equation} 
where $\mathrm{AP}(f)$ denotes standard empirical Average Precision computed by treating $S=1$ as positive and $S=0$ as negative. Consequently, $PAP_{\mathrm{SCAR}}$ and $\mathrm{AP}$ induce the same ordering over all scoring functions $f$. \end{theorem} 

\begin{proof} 
At any threshold $t$, the empirical precision obtained from the observed labels is \begin{align} 
\widehat{\mathrm{Prec}}_{\mathrm{SCAR}}(t) &= \frac{ \sum_{i=1}^{n} \mathbb{I}\{s_i=1,\ f(x_i)\ge t\} }{ \sum_{i=1}^{n} \mathbb{I}\{f(x_i)\ge t\} } \nonumber\\ 
& = \frac{ \widehat{\rho}\,\widehat R_{\mathrm{SCAR}}(t) }{ \widehat Q(t) }. \label{eq:prec_scar} 
\end{align} 
By contrast, the proxy precision used by \PAP{} is 
\begin{align} 
\widehat{\mathrm{Prec}}(t) &= \frac{ \widehat{\pi}\,\widehat R_{\mathrm{SCAR}}(t) }{ \widehat Q(t) } \nonumber\\ 
&= \frac{\widehat{\pi}}{\widehat{\rho}}\, \widehat{\mathrm{Prec}}_{\mathrm{SCAR}}(t). \label{eq:pap_scar_scaled_precision} 
\end{align} 
Moreover, because the IPW weights are constant under SCAR, the recall values and recall increments used by \PAP{} are exactly those used by standard AP on the observed labels. Substituting Eq.~\eqref{eq:pap_scar_scaled_precision} into the sum in Eq.~\eqref{eq:pap} therefore gives 
\begin{equation} 
PAP_{\mathrm{SCAR}}(f) = \frac{\widehat{\pi}}{\widehat{\rho}}\, \mathrm{AP}(s,f). \end{equation} 
Since $\widehat{\pi}/\widehat{\rho}>0$ is independent of $f$, multiplication by this factor does not change the ordering of scoring functions. \end{proof} 

Theorem~\ref{thm:pap_scar_equivalence} shows that, under SCAR, \PAP{} reduces to a positive rescaling of standard Average Precision on the observed labels. Under SAR, the inverse-propensity correction instead removes the feature-dependent positive-label selection bias. Thus, \PAP{} provides a unified PU model-selection criterion under both labeling mechanisms.

\section{Illustration with Synthetic Data}\label{sec:synthetic}
To validate the suitability of \PAP{} against standard AP and \ProxyAcc{} (Eq. \ref{eq:proxyacc}), we construct a two-dimensional dataset with 600 negatives and 150 positives, split evenly between an \emph{easy} and a \emph{hard} cluster, mirroring Figure \ref{fig:propensity}. Under SCAR, each positive is selected independently to be in the labeled set with probability $0.40$, regardless of cluster. Under SAR, easy-cluster positives are labeled with probability $0.80$ and hard-cluster positives with probability $0.12$, simulating a systematically under-observed subpopulation.

\begin{figure}
    \centering
    \includegraphics[width=\linewidth]{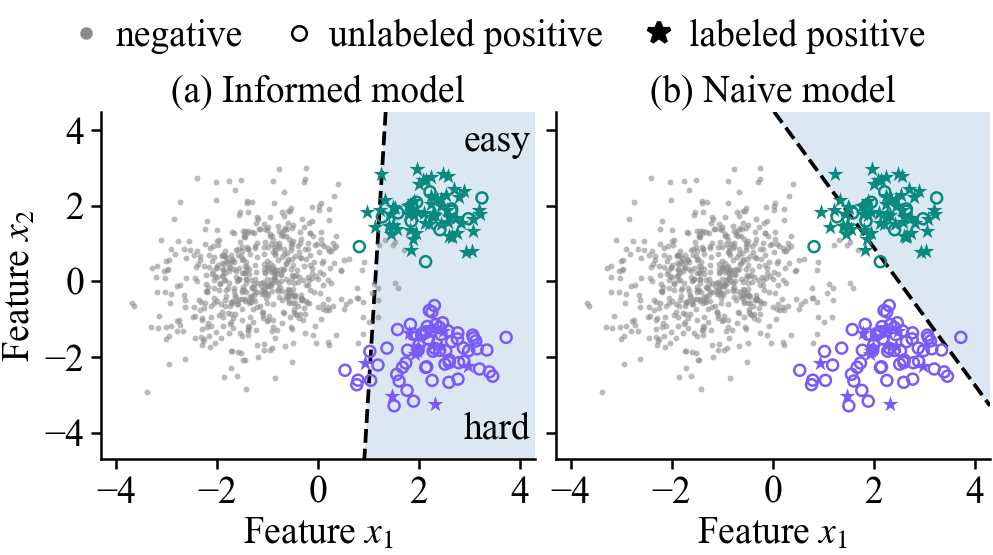}
    \caption{Informed and naive model decision boundary.}
    \label{fig:models}
\end{figure}

We train two classifiers: Informed (\textit{Inf.}) is an \emph{informed} logistic regression fit to the true labels $y$. Its decision boundary covers both positive clusters (Fig.~\ref{fig:models}(a)). Naive (\textit{Nai.}) is a logistic regression fit to SAR PU labels $s$. Because hard positives are rarely labeled, it effectively ignores the hard cluster (Fig.~\ref{fig:models}(b)). We use as an oracle measure the \emph{Oracle AP}: the Average Precision computed on the true validation labels (which is unavailable in practice).

\begin{table}[h]
\small
\centering
\begin{tabular}{lcccc}
\toprule
& \multicolumn{2}{c}{\textbf{SCAR}} & \multicolumn{2}{c}{\textbf{SAR}} \\
\cmidrule(lr){2-3}\cmidrule(lr){4-5}
\textbf{Measure} & Inf. & Nai. & Inf. & Nai. \\
\midrule
Oracle AP             & \textbf{0.98} & 0.91 & \textbf{0.98} & 0.91 \\
\midrule
Standard AP           & \textbf{0.41} & 0.39 & 0.41 & \textbf{0.75} \\
\ProxyAcc{}           & \textbf{0.97} & 0.90 & 0.97 & \textbf{0.99} \\
\PAP{}                & \textbf{0.92} & 0.88 & \textbf{0.88} & 0.79 \\
\bottomrule
\end{tabular}
\caption{Evaluation on the synthetic dataset. In \textbf{bold} the higher ranked model per measure. ``Informed'' (Inf.) is the best one in all scenarios. Under SAR, only \PAP{} selects the best model, aligned with Oracle AP.}
\label{tab:synthetic}
\end{table}

Table \ref{tab:synthetic} reports the results of this experiment. First, as expected, Oracle AP ranks the informed model above the naive one. Under SCAR, all measures agree with Oracle AP. Under SAR, both standard AP and Proxy Accuracy, computed on the PU validation set, fail to choose the best model. The naive model scores the easy positives, which dominate the labeled set, more confidently than the informed model, earning a higher AP. Proxy Accuracy, on the other hand, scores both models high because it cannot account for \emph{where} positives are labeled. It just treats all unlabeled as negative and the negative part dominates the calculation. \PAP{} on the other hand, correctly selects the informed model, by up-weighting the rarely-observed hard cluster via IPW in the validation set.

\section{Experiments with Real Data}\label{sec:experiments}
To further investigate the hypothesis that \PAP{} is an appropriate measure for model selection in PU validation, we perform an empirical evaluation on twelve benchmark datasets, commonly used in class-imbalance and PU learning research. The collection spans class priors from $1.0\%$ to $14.3\%$, sample sizes from 540 to 7603, and feature dimensionalities from 5 to 100, providing a diverse testbed for the comparison (Table \ref{tab:datasets}).

\begin{table}[h]
\small
\centering
\begin{tabular}{lcccc}
\toprule
\textbf{Dataset} & \textbf{$n$} & Features & \textbf{$\pi$} & \textbf{$n_+$} \\
\midrule
Climate      &   540 &  20 &  8.5\% &  46 \\
Cover        & 5,000 &  10 &  1.0\% &  50 \\
Letter       & 1,600 &  32 &  6.3\% & 100 \\
Mammography  & 5,000 &   6 &  2.6\% & 104 \\
MNIST        & 7,603 & 100 &  9.2\% & 700 \\
Poker        & 2,075 &  10 &  1.2\% &  25 \\
Satellite    & 5,000 &  36 &  1.5\% &  74 \\
Segment     & 2,308 &  18 & 14.3\% & 329 \\
Shuttle      & 5,000 &   9 &  6.4\% & 320 \\
Wilt         & 4,839 &   5 &  5.4\% & 261 \\
Wine         & 1,599 &  11 &  3.3\% &  53 \\
Yeast        & 1,004 &   8 &  9.9\% &  99 \\
\bottomrule
\end{tabular}
\caption{Dataset statistics. $\pi$ and $n_+$ denote the percentage and number of true positives in each dataset.}
\label{tab:datasets}
\end{table}

A central concern regarding modeling SAR in any PU experiment is that the data must exhibit non-uniform propensity. In our setting, we adopt a \emph{propensity-first} design. For each positive $x_i$, let $d_i$ denote the mean Euclidean distance to its $k$ nearest negatives (with $k = \lfloor \sqrt{n} \rfloor$). We normalise $\tilde d_i = d_i / \max_j d_j \in [0,1]$ and define the (raw) propensity as

\begin{equation}
  e_{\text{raw}}(x_i) \;=\; \tilde d_i^{\,\alpha},
\end{equation}
where the sharpness parameter $\alpha \ge 1$ amplifies the contrast between boundary-adjacent positives, with a small $d_i$ and well-separated ones, having a large $d_i$. We then rescale linearly so that the mean propensity equals $1-\rho$ (where $\rho$ is the target hidden ratio) and clip it to $[0.05, 0.95]$. The hiding probability of $x_i$ is $1 - e(x_i)$, drawn without replacement until $\lceil \rho \cdot n_+\rceil$ positives are hidden. We use $\alpha = 3.0$. Larger values of $\alpha$ push propensity towards the extremes and smaller ones make it approach SCAR. 

For each dataset and labeling assumption (SCAR, SAR), we perform a 70/30 stratified train-validation split. PU labeling is applied using the mechanism above for SAR and a uniform Bernoulli draw with success probability $1-\rho$ for SCAR. We evaluate three hidden-positive ratios: $\rho \in \{0.25, 0.50, 0.75\}$, corresponding to 75\%, 50\%, and 25\% of positives being revealed, respectively. In this setup, we train ten classifiers on the PU training set, spanning IPW-corrected baselines, SCAR-style EM \cite{elkan2008}, two SAR-aware EM methods (SAR-EM and LBE) \cite{Bekker2019, LBE2022}, the non-negative PU risk (nnPU) \cite{kiryo2017}, tree-based PU ensembles \cite{wilton2022pu}, and an oracle upper bound trained on the true labels (see Appendix 2). All measures are computed on the PU validation set and we include Oracle AP which uses true labels as the ground truth. For \PAP{} (oracle), which is the proposed measure, we provide the correct propensity scores, as defined above for the SAR case. Each configuration (dataset $\times$ assumption $\times$ ratio) is repeated for five independent trials with different random seeds. Mean score values are reported across trials. The ranking analysis aggregates oracle-AP ranks across all trials.

\begin{figure}
    \centering
    \includegraphics[width=\linewidth]{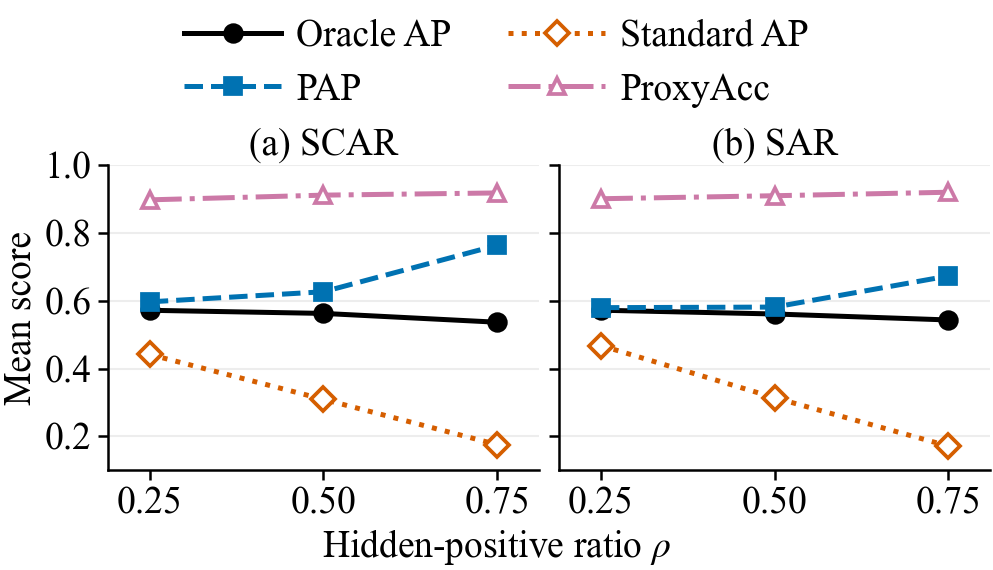}
    \caption{Mean absolute measure score across all (dataset, classifier) pairs as a function of hidden-positive ratio under SCAR and SAR. The ideal scenario for a measure is to follow the Oracle AP.}
    \label{fig:scores}
\end{figure}

Figure \ref{fig:scores} presents the scores of each measure across datasets and classifiers in the case of SCAR and SAR labeling and for different proportions of hidden positives. The ideal case for a measure would be to follow the Oracle AP exactly, as if it had access to true labels. Proxy Accuracy degenerates into a constant high score for all cases, due to the class imbalance and its inherent property of treating unlabeled data points in the validation set as negative. The naive AP deflates noticeably as $\rho$ grows, because hidden positives appear as false positives. Finally, \PAP{} stays quite close to oracle-AP, even in the hard SAR case, using the IPW correction. Due to space restrictions, the detailed results for each classifier and each dataset are presented in Appendix 2.

Although absolute scores, as per Figure \ref{fig:scores}, provide an insight of how each measure scores in PU data, they do not directly answer the model selection question. We address this through a ranking experiment. In each of the five trials for a given dataset and configuration, all ten classifiers are first ranked by their Oracle AP score from highest (rank 1) to lowest (rank 10). This ordering constitutes the ground truth. The classifier at rank 1 is objectively the best one. Then we measure the performance of each classifier using each competing measure (i.e., standard AP, \PAP{}, \ProxyAcc{}), obtaining three different rankings. This is the model recommended by the specific measure. We then look up the oracle-AP rank of the recommended classifier. A rank of 1 means the measure selected the objectively best classifier. A rank of $k > 1$ means the measure picked the $k$-th best classifier instead. We repeat this process for all five trials and compute one number per measure per dataset: the \textbf{average oracle-AP rank} of the classifier selected by that measure.

Table \ref{tab:mean_ranks} summarizes the results of this experiment, showing the mean ranks averaged across all datasets per measure. Under SCAR, standard AP and \PAP{} produce identical mean ranks. This is the empirical confirmation of  Eq.~\eqref{eq:pap_scar_scaled_ap}. The two measures are linearly correlated at every threshold. We expect therefore that any non-trivial advantage of \PAP{} over the standard AP must arise under SAR. Indeed, in this case, \PAP{} achieves the lowest mean rank among all measures at every ratio. Under SAR therefore, $\PAP$ is the strict best-of-class measure at every ratio of labeled positives. Again, Table \ref{tab:mean_ranks} confirms that Proxy Accuracy does not lead to good model selection, even under SCAR. For a more detailed presentation of the experimental results for different datasets, please check Appendix 2. It is worth noting that \PAP{} is at least as good or better than AP in each individual dataset under SAR, while it provides exactly the same result as AP under SCAR.


\begin{table}[!htb]
\small
\setlength{\tabcolsep}{3pt} 
\centering
\begin{tabularx}{0.99\linewidth}{@{}ll|cCCC@{}}
\toprule
$\rho$ & \textbf{Label} & \textbf{Oracle} & \textbf{AP} & \textbf{PAP} & \textbf{ProxyAcc} \\
\midrule
\multirow{2}{*}{0.25} & SCAR & 1.00 & 1.78$\pm$0.57 & 1.78$\pm$0.57 & 2.85$\pm$1.33 \\
                      & SAR  & 1.00 & 2.32$\pm$1.01 & \textbf{1.88}$\pm$0.71 & 3.52$\pm$1.60 \\
\midrule
\multirow{2}{*}{0.50} & SCAR & 1.00 & 2.57$\pm$1.17 & 2.57$\pm$1.17 & 3.03$\pm$1.44 \\
                      & SAR  & 1.00 & 2.68$\pm$1.46 & \textbf{2.05}$\pm$0.93 & 4.12$\pm$1.94 \\
\midrule
\multirow{2}{*}{0.75} & SCAR & 1.00 & 3.37$\pm$1.34 & 3.37$\pm$1.34 & 3.93$\pm$1.66 \\
                      & SAR  & 1.00 & 3.53$\pm$1.95 & \textbf{3.05}$\pm$1.87 & 3.80$\pm$1.97 \\
\bottomrule
\end{tabularx}
\caption{Mean oracle-AP rank across datasets, per measure. Oracle AP achieves 1.00 by design. A lower rank is better. In \textbf{bold} the best performing measure per scenario.}
\label{tab:mean_ranks}
\end{table}

To quantify the strength of \PAP{} versus the standard AP comparison we run a one-sided paired signed-rank test, treating each dataset as one paired observation (i.e., the mean rank of \PAP{} versus mean rank of standard AP across the 5 trials). The null hypothesis is that the two measures induce equally good model selection. The alternative is that \PAP{} yields a strictly lower mean rank than standard AP. In Table \ref{tab:wilcoxon}, we report the Wilcoxon statistic and its $p$-value across the twelve datasets. $\overline{\Delta}$ is the mean of (rank$_{\PAP{}}$ $-$ rank$_{\text{AP}}$), where negative values favour \PAP{}.

\begin{table}[h]
\small
\centering
\begin{tabular}{llcccccc}
\toprule
$\rho$ & \textbf{Label} & \textbf{W} & \textbf{T} & \textbf{L}
  & $\overline{\Delta}$ & $p$-value & \textbf{sig.} \\
\midrule
0.25 & SAR  & 5  & 7  & 0 & $-0.43$ & $0.021$ & $\checkmark$ \\
\midrule
0.50 & SAR  & 8  & 3  & 1 & $-0.63$ & $0.014$ & $\checkmark$ \\
\midrule
0.75 & SAR  & 6  & 6  & 0 & $-0.48$ & $0.013$ & $\checkmark$ \\
\bottomrule
\end{tabular}
\caption{Paired Wilcoxon signed-rank test of \PAP{} vs standard AP. Wins (W), ties (T), and losses (L) across all datasets, the difference of ranks $\overline{\Delta}$ and $p$-value. Statistical significance is marked with checkmark when $p < 0.05$.}
\label{tab:wilcoxon}
\end{table}

The test confirms that the gap between $\PAP$ and AP is significant in all three positive label ratios. For the SCAR case, no test is needed, since the results are identical.

\subsection{Practical Considerations: Model-Estimated Propensities}\label{sec:practical}
The results presented so far rest on two assumptions: (i) we know whether the labeling is SCAR- or SAR-like, and, (ii) under SAR, \PAP{} has access to the true propensity $e(x)$. In practice these assumptions are hard to satisfy. This section provides a practical solution for PU model selection when the assumptions cannot be satisfied.

The first step is to determine the labeling mechanism, when no appropriate domain knowledge exists. In such cases, the SCAR assumption can be tested by generating artificial labels that conform to SCAR and using them to approximate the null distribution of a test statistic \cite{scartest}. If SCAR holds, the observed label frequencies suffice to apply \PAP{}.

Under SAR, the propensity $e(x)$ is exactly the selection mechanism we cannot observe and so a practitioner using \PAP{} must \emph{estimate} it from the PU data. The question is then whether \PAP{} remains preferable to standard AP and Proxy Accuracy once the oracle propensity is replaced by an estimate.

A suitable estimate is readily available though. Any SAR-aware PU learner with an explicit propensity model yields $\hat{e}(x)$ as a by-product. To illustrate this, we use the LBE learner \cite{LBE2022}, which jointly fits a classifier $h(x)$ and a sample-selection model $\eta(x)$. We discard $h$ and reuse only $\eta(\cdot)$ as the propensity input to \PAP{}, giving the variant \PAP{} (LBE). For this experiment, $\eta$ is a fixed function of $x$, estimated once and applied identically to each candidate classifier, never tuned to the classifier being scored.

\begin{algorithm}[tb]
\caption{PU model selection \label{steps}}
\begin{algorithmic}[1]
\Input{Validation set, collection of classifiers}
\Output{Best classifier on validation set} 
\State Perform SCAR test
\If{SCAR-like labeling}
    \State Use label frequencies for \PAP{}
\Else
    \State Estimate propensities with LBE \cite{LBE2022}
    \State Use \PAP{} with the estimated propensities
\EndIf
\State Select classifier with best score on validation set
\Returns{Best classifier}
\end{algorithmic}
\end{algorithm}

Table~\ref{tab:practical} reports the mean oracle-AP rank of PAP (LBE), standard AP and PAP with the true propensity across the three hidden ratios. PAP (LBE) achieves a better mean rank than standard AP in all configurations, and under SAR it largely tracks PAP with the true propensity. Under SCAR it does even better, as LBE's propensities upweight difficult positives that happened to be labeled.

\begin{table}[h]
\small
\centering
\begin{tabular}{ccc|ccc}
\toprule
$\rho$ & \textbf{Label}
  & \textbf{PAP} & \textbf{AP} & \textbf{PAP (LBE)} & \textbf{ProxyAcc}\\
\midrule
\multirow{2}{*}{0.25} & SCAR & 1.78 & 1.78 & \textbf{1.63} & 2.85\\
                      & SAR  & 1.88 & 2.32 & \textbf{1.80} & 3.52\\
\midrule
\multirow{2}{*}{0.50} & SCAR & 2.57 & 2.57 & \textbf{2.23} & 3.03\\
                      & SAR  & 2.05 & 2.68 & \textbf{2.67} & 4.12\\
\midrule
\multirow{2}{*}{0.75} & SCAR & 3.37 & 3.37 & \textbf{2.97} & 3.93\\
                      & SAR  & 3.05 & 3.53 & \textbf{3.05} & 3.80\\
\bottomrule
\end{tabular}
\caption{Mean oracle-AP rank with a \emph{model-estimated} propensity averaged over all datasets. $\PAP$ (LBE) uses the propensity model $\eta(x)$ fitted by LBE (lower is better).}\label{tab:practical}
\end{table}

As an additional experiment, under SAR with 50\% hidden positives, we keep the trained classifiers fixed and change only the propensity given to \PAP{}, starting from the true propensity $e(x)$ of the labeled validation positives: (i)~\emph{logit noise}, $\hat{e}(x) = \mathrm{sigmoid}\bigl(\operatorname{logit} e(x) + \sigma\,\varepsilon_x\bigr)$ with $\varepsilon_x \sim \mathcal{N}(0,1)$ drawn independently per labeled positive; (ii)~\emph{shrinkage toward the mean}, which mimics underestimated selection bias, $\hat{e}(x) = (1-\lambda)\,e(x) + \lambda\,\bar{e}$ with $\bar{e}$ the mean true propensity of the labeled positives; and (iii)~\emph{reversal}, assigning the same propensity values in the opposite order.

Table~\ref{tab:propensity_robustness} reports the mean oracle-AP rank (lower is better) and Kendall's $\tau$ between the rankings of \PAP{} and Oracle AP (higher is better), as mean$\pm$SD across the 12 datasets.

\begin{table}[h]
\small
\centering
\begin{tabular}{@{}lcc@{}}
\toprule
\textbf{Propensity given to PAP} & \textbf{Rank} $\downarrow$ & \textbf{Kendall} $\tau$ $\uparrow$ \\
\midrule
True propensity                    & 2.05$\pm$0.93 & 0.59$\pm$0.18 \\
\midrule
True + logit noise, $\sigma = 0.5$ & 2.18$\pm$1.59 & 0.57$\pm$0.20 \\
True + logit noise, $\sigma = 1$   & 2.10$\pm$1.31 & 0.57$\pm$0.16 \\
True + logit noise, $\sigma = 2$   & 2.62$\pm$1.25 & 0.49$\pm$0.19 \\
\midrule
Shrunk to mean, $\lambda = 0.25$   & 2.42$\pm$1.64 & 0.58$\pm$0.19 \\
Shrunk to mean, $\lambda = 0.5$    & 2.48$\pm$1.60 & 0.57$\pm$0.20 \\
Shrunk to mean, $\lambda = 0.75$   & 2.62$\pm$1.87 & 0.56$\pm$0.20 \\
\midrule
Reversed order                     & 2.68$\pm$1.89 & 0.49$\pm$0.25 \\
\bottomrule
\end{tabular}
\caption{Robustness of \PAP{} to misspecified propensities.}
\label{tab:propensity_robustness}
\end{table}

With moderate noise and shrinkage, \PAP{} keeps its rank between the oracle value and that of standard AP. A reversed propensity leads to the worst ordering, but still not worse than standard AP. In summary, the oracle propensity is not a prerequisite for \PAP{} to be useful. Utilizing a propensity estimated by a SAR-aware learner yields a model-selection criterion as useful as having the actual propensity.

\section{Conclusions}\label{sec:conclusion}
We introduced Proxy Average Precision (\PAP{}), an IPW-corrected measure for model selection on SAR-like PU validation sets under class imbalance, addressing two limitations of existing PU validation measures: (a) it exploits the full ranking like AP, and (b) it corrects for non-uniform labeling propensity. We have shown that \PAP{} recovers the true Average Precision under SCAR, as well as under SAR once labeled-positive recall is IPW-corrected. Empirically, on synthetic and real data, \PAP{} selects better classifiers than standard AP and Proxy Accuracy on a majority of datasets across all hidden-positive ratios under SAR. Finally, we addressed the case where propensities are unknown, showing that \PAP{} remains robust when propensities are estimated by the PU learner LBE. Future work will apply the proposed measure across several real-world problems and data modalities.

\bibliography{references}

\section{Appendix: Proofs}
Here you will find some of the proofs supporting the theoretical results of the main paper.

\begin{lemma}[Inverse-propensity identity]
If $e(x) > 0$, then for any integrable $g$,
\begin{equation}
\mathbb{E}_{p(x \mid Y=+1)}[g(X)]
\;=\;
\frac{\mathbb{E}_{p(x \mid Y=+1, S=1)}\!\left[\,g(X)/e(X)\,\right]}
     {\mathbb{E}_{p(x \mid Y=+1, S=1)}\!\left[\,1/e(X)\,\right]}.
\label{eq:ipw_identity}
\end{equation}
\end{lemma}

\begin{proof}\label{proof:ipw_identity}
Let $q(x):=p(x\mid Y=+1,S=1)$. From Eq. (10), we have
    $q(x) = \dfrac{e(x)\,p(x\mid Y=+1)}{c}$ where $c:=\mathbb{E}[e(X)\mid Y=+1]$.
Thus,
\begin{align}
\mathbb{E}_{q(x)}\!\left[\frac{g(X)}{e(X)}\right]
&= \int \frac{g(x)}{e(x)} \cdot q(x)\,dx  \\ \nonumber 
& =\int \frac{g(x)}{e(x)}\cdot \frac{e(x)\,p(x\mid Y=+1)}{c}\,dx \\ \nonumber 
&=\frac{1}{c}\int g(x)\,p(x\mid Y=+1)\,dx \\ \nonumber
& = \frac{1}{c}\,\mathbb{E}_{p(x\mid Y=+1)}[g(X)], \\
\mathbb{E}_{q(x)}\!\left[\frac{1}{e(X)}\right]
&= \int \frac{1}{e(x)}\cdot \frac{e(x)\,p(x\mid Y=+1)}{c}\,dx \\ \nonumber
& = \frac{1}{c}\int p(x\mid Y=+1)\,dx
= \frac{1}{c},
\end{align} given that $\int p(x\mid Y=+1)\,dx=1$. \footnote{Because 
$\int p(x\mid Y=+1)\,dx$ is a conditional probability density (or mass) function over $x$
, by definition it must sum to 1. Thus, $\frac{1}{c}\int p(x\mid Y=+1)\,dx = \frac{1}{c}$.} Taking the ratio of these two quantities yields~\eqref{eq:ipw_identity}.
\end{proof}

\begin{proposition}[Population exactness, SAR]
Under the SAR labeling mechanism with $e(x) > 0$ and known $\pi$, for every scoring function $f$,
\begin{equation}
\mathrm{AP}_{\mathrm{SAR}}(f)
:= 
\int_{-\infty}^{+\infty}
   \frac{\pi\, R_f^{SAR}(t)}{Q_f(t)}\, dR_f^{SAR}(t)
= \mathrm{AP}(f).
\end{equation}
\end{proposition}

\begin{proof}\label{proof:equivalance}
Equation (8) $\mathrm{Prec}(t) = \pi R_f(t)/Q_f(t)$, expressing the Bayes identity, is a pointwise statement about the joint distribution of $(X, Y)$ and is independent of the labeling mechanism. Thus it holds even if $S$ was never observed. Substituting into (9) therefore reproduces $\mathrm{AUPRC}(f)$ in the SAR case as well. The only practical difference is that $R_f(t)$ must be estimated via IPW, that is using $R_f^{SAR}$ from Eq. (13),  rather than the naive labeled-positive sample mean.
\end{proof}

\section{Appendix: Empirical evaluation details}\label{app:evaluation_details}
This section lists the classifiers used in our experimental setting and the detailed ranking results under all configurations. Identifying the best classifier or tuning all classifiers to achieve the best predictions is beyond the scope of this work. 

Table \ref{tab:classifiers} provides the list of classifiers, which includes an IPW-corrected baseline, eight PU-specific learning algorithms covering different inductive biases (ensembling, label-frequency correction, reliable-negatives, SCAR-style EM, two SAR-aware EM variants, the non-negative PU risk, and a tree ensemble), and last, an oracle upper bound.

\begin{figure*}[ht]
    \centering
    \includegraphics[width=0.95\linewidth]{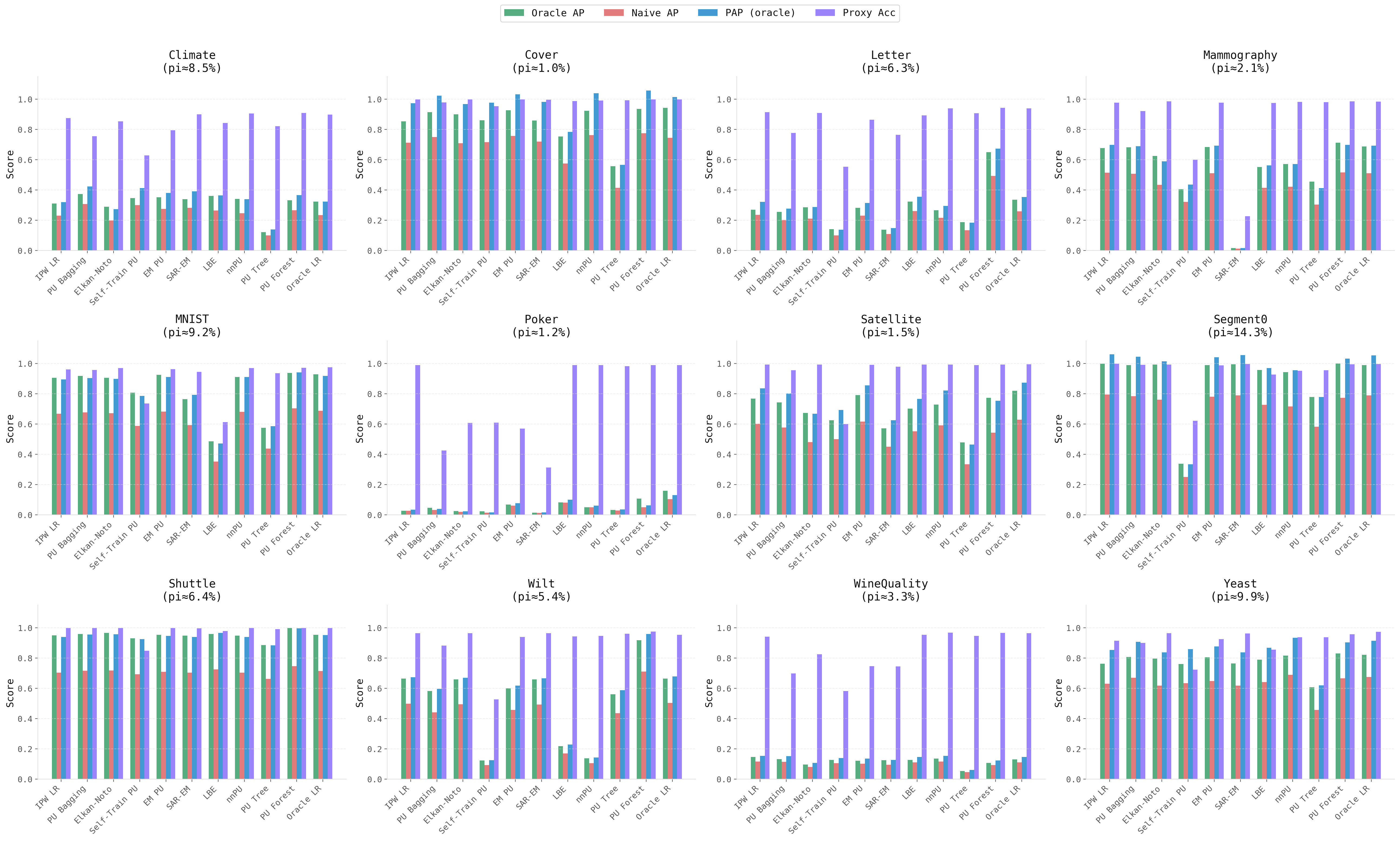}
    \caption{Per classifier measure comparison under SCAR for 25\% hidden positives. Results are macro-averaged across five trials for each dataset.}
    \label{fig:scar25}
\end{figure*}

\begin{figure*}[ht]
    \centering
    \includegraphics[width=0.95\linewidth]{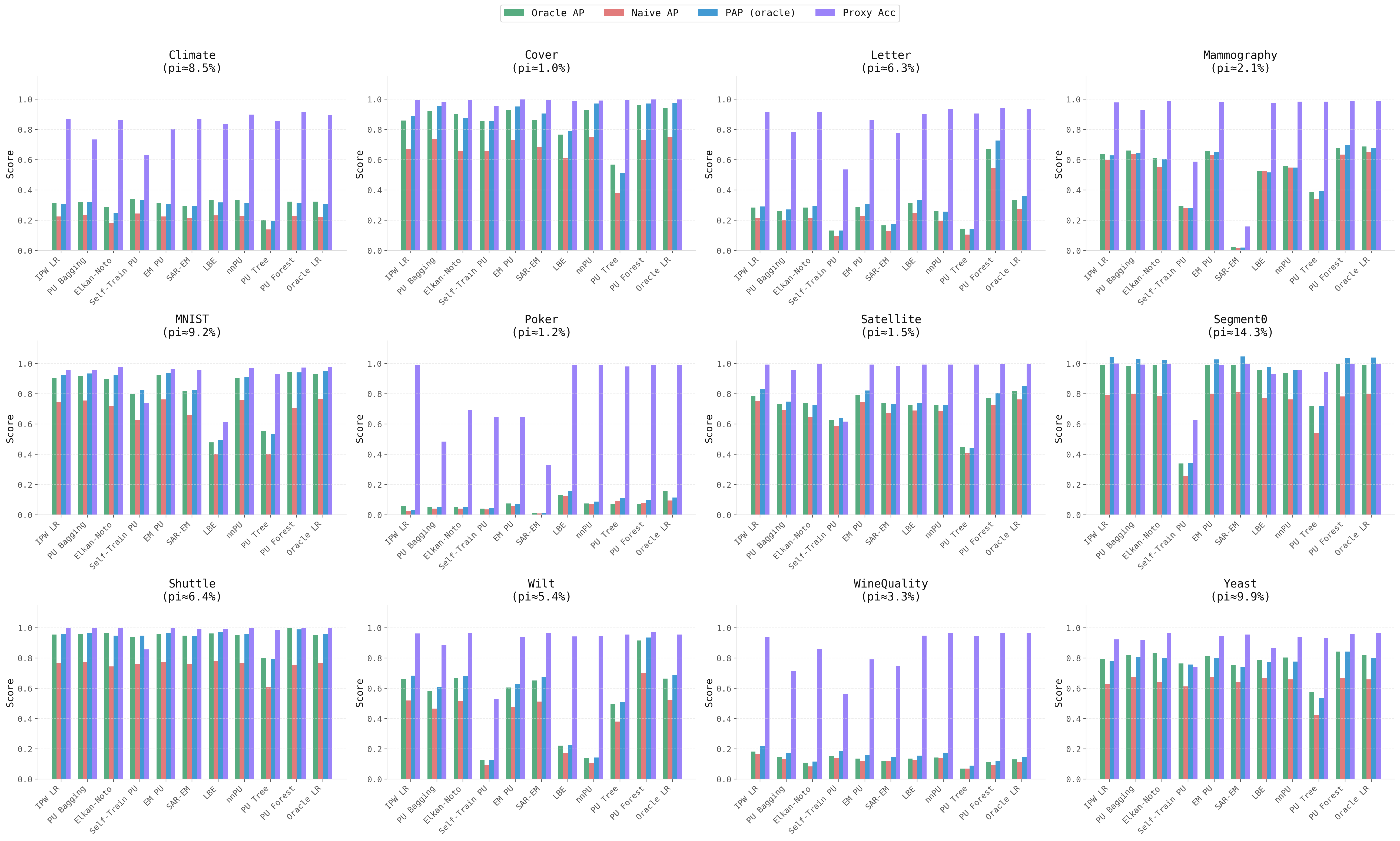}
    \caption{Per classifier measure comparison under SAR for 25\% hidden positives. Results are macro-averaged across five trials for each dataset.}
    \label{fig:sar25}
\end{figure*}

\begin{figure*}[ht]
    \centering
    \includegraphics[width=0.95\linewidth]{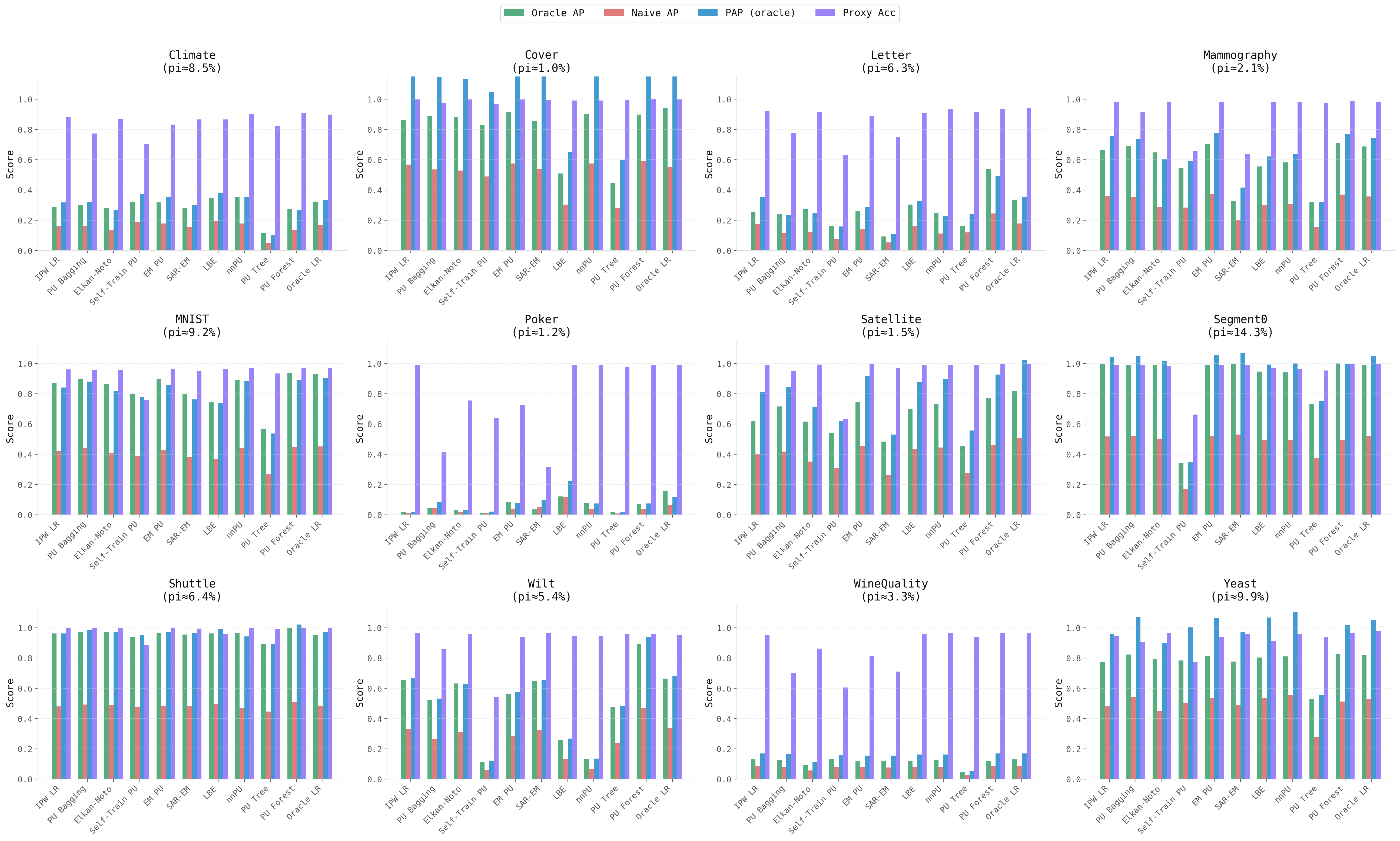}
    \caption{Per classifier measure comparison under SCAR for 50\% hidden positives. Results are macro-averaged across five trials for each dataset.}
    \label{fig:scar50}
\end{figure*}

\begin{figure*}[ht]
    \centering
    \includegraphics[width=0.95\linewidth]{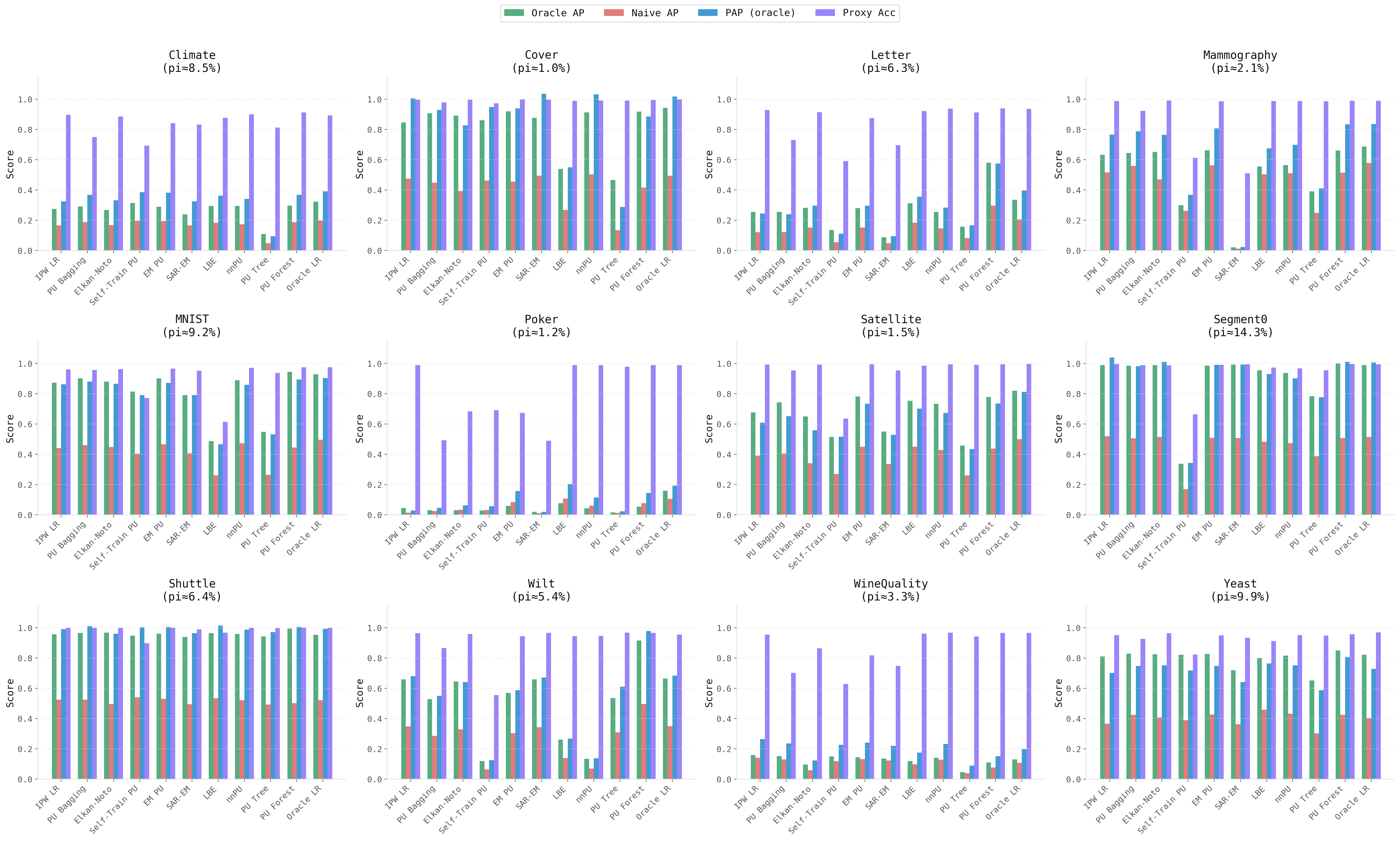}
    \caption{Per classifier measure comparison under SAR for 50\% hidden positives. Results are macro-averaged across five trials for each dataset.}
    \label{fig:sar50}
\end{figure*}

\begin{figure*}[ht]
    \centering
    \includegraphics[width=0.95\linewidth]{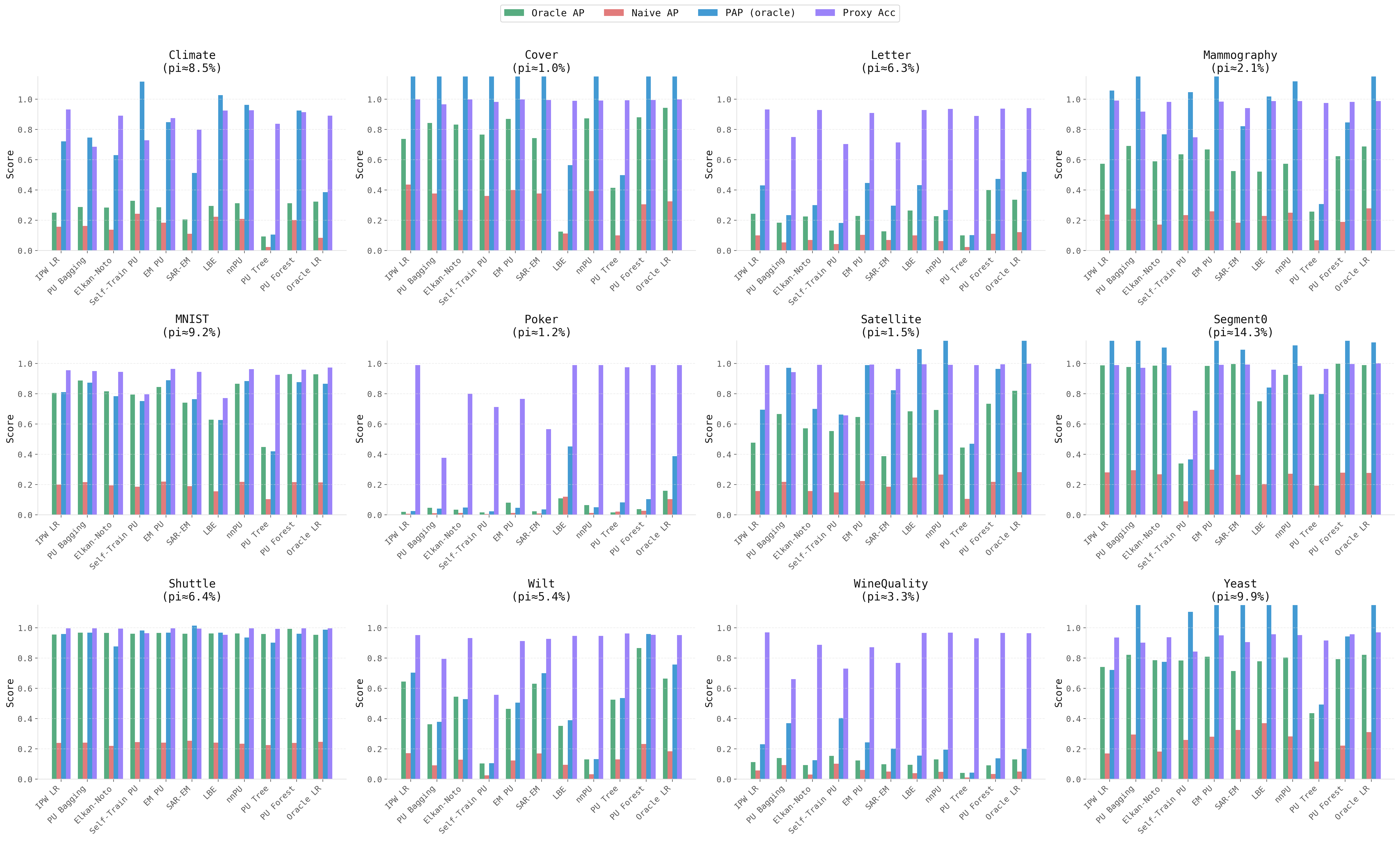}
    \caption{Per classifier measure comparison under SCAR for 75\% hidden positives. Results are macro-averaged across five trials for each dataset.}
    \label{fig:scar75}
\end{figure*}

\begin{figure*}[ht]
    \centering
    \includegraphics[width=0.95\linewidth]{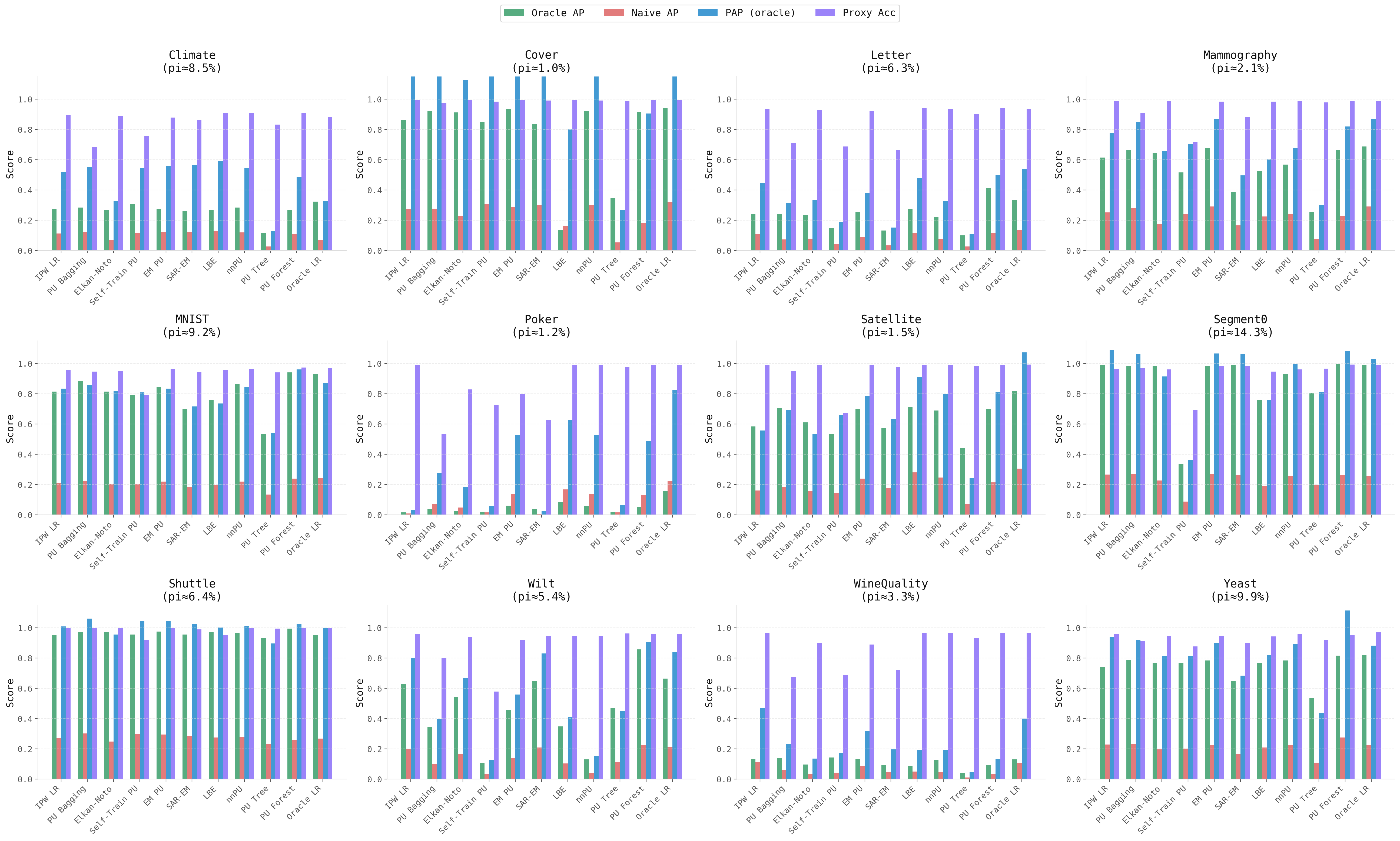}
    \caption{Per classifier measure comparison under SAR for 75\% hidden positives. Results are macro-averaged across five trials for each dataset.}
    \label{fig:sar75}
\end{figure*}

Figures \ref{fig:scar25} - \ref{fig:sar75} summarize the per-classifier measure comparison. They show the performance of each classifier, for each evaluated measure and for each dataset. 

Tables \ref{tab:oracle_ap_rank_scar_25} - \ref{tab:oracle_ap_rank_sar_75} present the ranking results under SCAR and SAR in all datasets across all percentages of hidden positive examples.

\begin{table*}[ht]
\centering
\caption{Classifiers compared in the experiments.}
\label{tab:classifiers}
\begin{tabular}{lp{15cm}}
\toprule
\textbf{Classifier} & \textbf{Description} \\
\midrule
IPW LR          & Logistic regression with sample weights $1/\hat{e}(x)$. \\
\midrule
PU Bagging      & Ensemble of LRs, each trained on all labeled positives and random subsample of unlabeled      instances. \\
Elkan-Noto      & Score $f(x)/\hat{c}$ where $\hat{c} = \mathbb{E}[f(x) \mid S{=}1]$ \\
Self-Train PU   & Iterative reliable-negatives: at each of 5 rounds score all unlabeled, keep the bottom 30\% as reliable negatives, retrain on labeled positives and reliable negatives. \\
EM PU           & Initialise with Elkan-Noto, iterate E-step (soft weights $w_i = P(y{=}1\mid x_i)$
                  for unlabeled) and M-step (weighted LR) for 5 rounds. \\
SAR-EM          & SAR-aware joint EM of the
                  classifier $f$ and the propensity score
                  $e(x) = P(s{=}1 \mid x, y{=}1)$  \\
LBE             & SAR-aware joint EM of a classifier
                  $h(x)$ and a sample-selection model $\eta(x)$ with a
                  different parameterisation of $P(s \mid x, y)$ from
                  SAR-EM, implemented as linear models. \\
nnPU            & Linear scorer trained on the non-negative PU risk
                  $\pi\,\mathbb{E}_P[\ell(g,+1)] + \max(0,\,
                  \mathbb{E}_U[\ell(g,-1)] - \pi\,\mathbb{E}_P[\ell(g,-1)])$
                  with logistic surrogate loss. \\
PU Forest       & PU Extra Trees ensemble (50 trees, max depth 10) using
                  the nnPU risk inside each tree. \\
\midrule
Oracle LR       & Logistic regression on true labels $y$ (upper bound). \\
\bottomrule
\end{tabular}
\end{table*}

\begin{table}[ht]
\centering
\caption{Per dataset average ranking results under \underline{SCAR} with 25\% hidden positives.}
\label{tab:oracle_ap_rank_scar_25}
\begin{tabular}{lc|ccc}
\toprule
\textbf{Dataset} & \textbf{True AP} & \textbf{AP} & \textbf{PAP} & \textbf{ProxyAcc} \\
\midrule
Climate & 1.00 & 2.00 & 2.00 & 2.40 \\
Cover & 1.00 & 2.40 & 2.40 & 3.20 \\
Letter & 1.00 & 1.00 & 1.00 & 2.60 \\
Mammography & 1.00 & 2.20 & 2.20 & 4.20 \\
MNIST & 1.00 & 1.00 & 1.00 & 2.60 \\
Poker & 1.00 & 1.80 & 1.80 & 2.40 \\
Satellite & 1.00 & 2.20 & 2.20 & 1.80 \\
Segment & 1.00 & 2.40 & 2.40 & 2.00 \\
Shuttle & 1.00 & 1.40 & 1.40 & 2.40 \\
Wilt & 1.00 & 1.00 & 1.00 & 1.00 \\
Wine & 1.00 & 1.60 & 1.60 & 6.20 \\
Yeast & 1.00 & 2.40 & 2.40 & 3.40 \\
\midrule
\textbf{Mean} & 1.00 & \textbf{1.78} & \textbf{1.78} & 2.85 \\
\bottomrule
\end{tabular}
\end{table}

\begin{table}[ht]
\centering
\caption{Per dataset average ranking results under \underline{SAR} with 25\% hidden positives.}
\label{tab:oracle_ap_rank_sar_25}
\begin{tabular}{lc|ccc}
\toprule
\textbf{Dataset} & \textbf{True AP} & \textbf{AP} & \textbf{PAP} & \textbf{ProxyAcc} \\
\midrule
Climate     & 1.00 & 3.40 & 3.40 & 5.20 \\
Cover        & 1.00 & 3.00 & 2.60 & 4.40 \\
Letter        & 1.00 & 1.00 & 1.00 & 1.40 \\
Mammography   & 1.00 & 1.20 & 1.20 & 3.00 \\
MNIST        & 1.00 & 3.80 & 1.80 & 3.00 \\
Poker         & 1.00 & 1.60 & 1.60 & 3.20 \\
Satellite    & 1.00 & 1.80 & 1.80 & 4.00 \\
Segment    & 1.00 & 3.00 & 2.00 & 2.60 \\
Shuttle      & 1.00 & 3.40 & 1.80 & 3.80 \\
Wilt          & 1.00 & 1.00 & 1.00 & 1.40 \\
Wine  & 1.00 & 2.00 & 1.80 & 7.20 \\
Yeast        & 1.00 & 2.60 & 2.60 & 3.00 \\
\midrule
\textbf{Mean}                      & 1.00 & 2.32 & \textbf{1.88} & 3.52 \\
\bottomrule
\end{tabular}
\end{table}

\begin{table}[ht]
\centering
\caption{Per dataset average ranking results under \underline{SCAR} with 50\% hidden positives.}
\label{tab:oracle_ap_rank_scar_50}
\begin{tabular}{lc|ccc}
\toprule
\textbf{Dataset} & \textbf{True AP} & \textbf{AP} & \textbf{PAP} & \textbf{ProxyAcc} \\
\midrule
Climate       & 1.00 & 3.40 & 3.40 & 3.20 \\
Cover       & 1.00 & 4.00 & 4.00 & 6.00 \\
Letter        & 1.00 & 1.20 & 1.20 & 2.80 \\
Mammography   & 1.00 & 2.00 & 2.00 & 3.20 \\
MNIST        & 1.00 & 2.20 & 2.20 & 1.40 \\
Poker         & 1.00 & 2.40 & 2.40 & 2.00 \\
Satellite     & 1.00 & 1.80 & 1.80 & 1.20 \\
Segment     & 1.00 & 4.60 & 4.60 & 2.60 \\
Shuttle       & 1.00 & 3.40 & 3.40 & 1.80 \\
Wilt          & 1.00 & 1.00 & 1.00 & 3.00 \\
Wine   & 1.00 & 1.40 & 1.40 & 4.80 \\
Yeast         & 1.00 & 3.40 & 3.40 & 4.40 \\
\midrule
\textbf{Mean}                      & 1.00 & \textbf{2.57} & \textbf{2.57} & 3.03 \\
\bottomrule
\end{tabular}
\end{table}

\begin{table}[ht]
\centering
\caption{Per dataset average ranking results under \underline{SAR} with 50\% hidden positives.}
\label{tab:oracle_ap_rank_sar_50}
\begin{tabular}{lc|ccc}
\toprule
\textbf{Dataset} & \textbf{True AP} & \textbf{AP} & \textbf{PAP} & \textbf{ProxyAcc} \\
\midrule
Climate       & 1.00 & 1.60 & 1.60 & 4.60 \\
Cover        & 1.00 & 4.60 & 4.40 & 5.20 \\
Letter        & 1.00 & 1.40 & 1.20 & 3.40 \\
Mammography   & 1.00 & 1.80 & 1.40 & 3.80 \\
MNIST        & 1.00 & 1.80 & 1.80 & 1.40 \\
Poker        & 1.00 & 1.80 & 1.80 & 3.00 \\
Satellite     & 1.00 & 2.40 & 1.80 & 1.80 \\
Segment     & 1.00 & 3.00 & 2.60 & 2.60 \\
Shuttle      & 1.00 & 5.00 & 2.80 & 4.80 \\
Wilt         & 1.00 & 1.00 & 1.00 & 4.20 \\
Wine  & 1.00 & 2.60 & 1.60 & 8.40 \\
Yeast      & 1.00 & 5.20 & 2.60 & 6.20 \\
\midrule
\textbf{Mean}                      & 1.00 & 2.68 & \textbf{2.05} & 4.12 \\
\bottomrule
\end{tabular}
\end{table}

\begin{table}[ht]
\centering
\caption{Per dataset average ranking results under \underline{SCAR} with 75\% hidden positives.}
\label{tab:oracle_ap_rank_scar_75}
\begin{tabular}{lc|ccc}
\toprule
\textbf{Dataset} & \textbf{True AP} & \textbf{AP} & \textbf{PAP} & \textbf{ProxyAcc} \\
\midrule
Climate     & 1.00 & 2.80 & 2.80 & 5.80 \\
Cover       & 1.00 & 3.80 & 3.80 & 4.60 \\
Letter        & 1.00 & 1.80 & 1.80 & 1.60 \\
Mammography   & 1.00 & 4.20 & 4.20 & 5.20 \\
MNIST         & 1.00 & 4.80 & 4.80 & 2.20 \\
Poker         & 1.00 & 3.20 & 3.20 & 2.40 \\
Satellite    & 1.00 & 3.20 & 3.20 & 2.60 \\
Segment     & 1.00 & 4.20 & 4.20 & 3.20 \\
Shuttle       & 1.00 & 4.80 & 4.80 & 6.60 \\
Wilt         & 1.00 & 1.20 & 1.20 & 4.60 \\
Wine  & 1.00 & 1.40 & 1.40 & 5.60 \\
Yeast       & 1.00 & 5.00 & 5.00 & 2.80 \\
\midrule
\textbf{Mean}                      & 1.00 & \textbf{3.37} & \textbf{3.37} & 3.93 \\
\bottomrule
\end{tabular}
\end{table}

\begin{table}[ht]
\centering
\caption{Per dataset average ranking results under \underline{SAR} with 75\% hidden positives.}
\label{tab:oracle_ap_rank_sar_75}
\begin{tabular}{lc|ccc}
\toprule
\textbf{Dataset} & \textbf{True AP} & \textbf{AP} & \textbf{PAP} & \textbf{ProxyAcc} \\
\midrule
Climate     & 1.00 & 2.00 & 2.00 & 6.80 \\
Cover        & 1.00 & 7.60 & 7.60 & 8.00 \\
Letter     & 1.00 & 2.80 & 2.80 & 1.60 \\
Mammography   & 1.00 & 2.40 & 2.20 & 3.00 \\
MNIST        & 1.00 & 4.00 & 2.00 & 2.20 \\
Poker        & 1.00 & 2.00 & 1.60 & 2.80 \\
Satellite    & 1.00 & 1.80 & 1.80 & 4.00 \\
Segment   & 1.00 & 3.80 & 2.80 & 1.60 \\
Shuttle     & 1.00 & 6.00 & 4.00 & 2.60 \\
Wilt         & 1.00 & 1.80 & 1.60 & 4.40 \\
Wine  & 1.00 & 2.40 & 2.40 & 4.40 \\
Yeast       & 1.00 & 5.80 & 5.80 & 4.20 \\
\midrule
\textbf{Mean}                      & 1.00 & 3.53 & \textbf{3.05} & 3.80 \\
\bottomrule
\end{tabular}
\end{table}

\begin{table}[ht]
\centering
\caption{Per dataset oracle-AP rank  per measure averaged over all positive ratios $\{25,50,75\}\%$, under \underline{SAR} scenario. Oracle AP is 1.00 by construction and a lower rank is better. \textbf{Bold} values indicate the best performing measure per case.}
\label{tab:sar_rank_avg_ratios}
\begin{tabular}{lc|ccc}
\toprule
\textbf{Dataset} & \textbf{True AP} & \textbf{AP} & \textbf{PAP} & \textbf{ProxyAcc} \\
\midrule
Climate       & 1.00 &\textbf{ 2.33} & \textbf{2.33} & 5.53 \\
Cover         & 1.00 & 5.07 & \textbf{4.87} & 5.87 \\
Letter        & 1.00 & 1.73 & \textbf{1.67} & 2.13 \\
Mammography   & 1.00 & 1.80 & \textbf{1.53} & 3.27 \\
MNIST         & 1.00 & 3.20 & \textbf{2.00} & 2.20 \\
Poker         & 1.00 & 1.80 & \textbf{1.67} & 3.00 \\
Satellite     & 1.00 & 2.00 & \textbf{1.80} & 3.27 \\
Segment       & 1.00 & 3.27 & \textbf{2.47} & 2.27 \\
Shuttle       & 1.00 & 4.80 & \textbf{2.80} & 3.73 \\
Wilt          & 1.00 & 1.27 & \textbf{1.20} & 3.33 \\
Wine          & 1.00 & 2.33 & \textbf{1.93} & 6.67 \\
Yeast         & 1.00 & 4.53 & \textbf{3.67} & 4.47 \\
\midrule
\textbf{Mean} & 1.00 & 2.84 & \textbf{2.33} & 3.81 \\
\bottomrule
\end{tabular}
\end{table}

Focusing on the more challenging SAR scenario, the results per dataset can be seen in Table ~\ref{tab:sar_rank_avg_ratios}. There we compare the performance of all measures in the different datasets, averaged over the three hidden-positive ratios $\{25,50,75\}\%$. Interestingly, the variation on the actual rank values between datasets is indicative of the intricacies and diversity of the collected benchmark. From the other two measures, standard AP is better than ProxyAcc in $8/12$ cases, as expected due to better handling cases with great class imbalance.

\end{document}